\documentclass[10pt,twocolumn,letterpaper]{article}
\usepackage[utf8]{inputenc}
\usepackage[T1]{fontenc}

\usepackage[pagenumbers]{cvpr}

\definecolor{cvprblue}{rgb}{0.21,0.49,0.74}
\usepackage[breaklinks,colorlinks,allcolors=cvprblue]{hyperref}

\title{High-quality deep learning-based image synthesis for bronchoscopy}

\author{Haowei Huang \qquad Marian Himstedt\thanks{Corresponding author}\\
Technical University of Applied Sciences L\"ubeck, Germany
}

\begin{document}
\maketitle

\begin{abstract}
Virtual bronchoscopy simulators provide safe medical training environments and valuable synthetic data, but their utility is limited by a significant visual domain gap compared to real clinical images. To address this discrepancy, we propose a novel image synthesis framework utilizing a ControlNet-conditioned diffusion model. Our method separates anatomical structure control from texture generation. Specifically, depth maps extracted via DepthAnything-V2 serve as spatial conditions to preserve airway geometry, while a pre-trained Stable Diffusion model, guided by text prompts, synthesizes realistic tissue textures and specular reflections. We evaluated the proposed framework on the clinical Edinburgh bronchoscopy dataset against a baseline conditional GAN (BronchoGAN). Experimental results demonstrate that our approach significantly improves the perceptual realism of synthesized images, reducing the Fréchet Inception Distance (FID) from 185.08 to 131.46 and the Learned Perceptual Image Patch Similarity (LPIPS) score from 0.4027 to 0.3500. While exhibiting slightly lower pixel-level metrics due to the perception-distortion tradeoff, the generated images maintain strict anatomical consistency, proving the framework's potential to enhance virtual medical training systems.
\end{abstract}


\section{Introduction}

Virtual bronchoscopy simulators provide safe training environments and valuable synthetic data \cite{1, 2}, but their utility is limited by a significant visual "domain gap" compared to real clinical images \cite{3}. Simulated renderings typically lack real-world biological details such as irregular mucosal surfaces, vessels, and unpredictable specular reflections \cite{4, 5}, which severely degrades the performance of AI models in clinical settings \cite{3}. 

While Generative Adversarial Networks (GANs) are widely used for cross-domain translation \cite{6, 7}, they often struggle to preserve fine anatomical structures. Specialized methods like BronchoGAN \cite{1} introduce intermediate depth representations to maintain structural consistency, yet they still face GAN-inherent limitations, including training instability and difficulties in synthesizing highly detailed textures \cite{1, 8}. 

\begin{figure}[htbp]
    \centering
    \includegraphics[width=\linewidth]{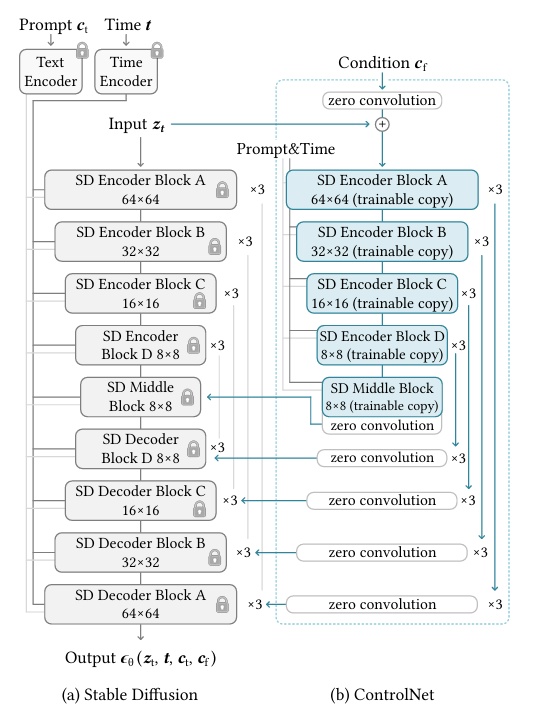} 
    \caption{Stable Diffusion's U-net architecture connected with a ControlNet on the encoder blocks and middle block. Image adapted from \cite{10}.}
    \label{fig:controlnet}
\end{figure}

Recently, diffusion models have demonstrated superior capabilities in generating complex, high-fidelity textures with stable training dynamics \cite{8, 9}. To introduce precise spatial control, ControlNet \cite{10} utilizes zero-initialized convolution layers, as illustrated in Fig. \ref{fig:controlnet}. This architecture allows the network to learn condition-specific spatial transformations (e.g., from depth maps) without compromising the pre-trained generative priors \cite{10}.

To bridge the visual domain gap in bronchoscopy simulation, we propose a framework that explicitly separates structural control from texture generation. Our main contributions are:
\begin{itemize}
    \item We propose a ControlNet-based diffusion framework where depth images act as spatial conditions to strictly preserve airway geometry, while text prompts guide the synthesis of realistic textures.
    \item Comprehensive evaluations demonstrate that our approach significantly outperforms the GAN-based baseline (BronchoGAN) in perceptual realism, successfully generating natural illumination and complex tissue details essential for virtual medical training.
\end{itemize}

\section{Material and Methods}

\subsection{Material}
The dataset utilized in this study is derived from the publicly available Edinburgh bronchoscopy dataset \cite{12}, which contains high-fidelity clinical sequences capturing diverse anatomical regions of the human airway. For our experiments, a subset consisting of 300 high-quality frames was designated for training, while an independent set of 100 frames was reserved for testing and evaluation. 

The data preprocessing pipeline involved frame extraction from the raw video sequences, followed by image resizing and normalization to establish a standardized input format. To bridge the modality gap, virtual simulator images and their corresponding domain-agnostic representations were synchronized. Specifically, the spatial alignment and generation of the image-depth pairs were conducted following the methodology established in the BronchoGAN framework \cite{1}, ensuring accurate spatial correspondence before their integration into the downstream deep learning pipeline.

\subsection{Methods}

The proposed framework addresses the visual domain gap by explicitly decoupling structural geometric control from appearance texture generation. The architecture is implemented using the \texttt{diffusers} library \cite{13} and operates through a comprehensive four-step generation pipeline.

\textbf{1. Depth Extraction and Condition Encoding:} 
Direct RGB-to-RGB translation often fails because virtual simulator images contain unrealistic lighting and simplified textures. To mitigate this, we employ depth maps as an intermediate, domain-agnostic representation. For an input virtual frame $x_i^{(RGB)}$, the depth map $D_i$ is extracted using the monocular depth estimation model DepthAnything-V2 \cite{11}:
\begin{equation}
    D_i = F_{DA}(x_i^{(RGB)})
    \label{eq:depth}
\end{equation}
These depth images successfully isolate the spatial geometry—such as bronchial branch boundaries and wall curvature—from artificial domain textures. The ControlNet utilizes a lightweight conditioning encoder to compress this depth information into feature maps compatible with the diffusion U-Net, ensuring the spatial layout of the airway is strictly preserved.

\textbf{2. Denoising and Structural Injection:} 
The central denoising stage generates the image progressively through multiple iterative steps. Unlike BronchoGAN \cite{1}, which translates depth inputs through a single conditional GAN generator pass, our approach adds a parallel trainable ControlNet branch alongside a frozen Stable Diffusion U-Net backbone \cite{10}. The encoded depth features are injected into the frozen backbone via zero-initialized convolution layers (zero convolutions). Because the weights are initialized to zero, the ControlNet output is strictly zero at the beginning of training, making the network behave exactly like the unmodified Stable Diffusion model. This mathematical constraint ensures highly stable training dynamics, protecting the pre-trained generative priors from random noise while safely merging anatomical structures with realistic textures.

\textbf{3. Semantic Guidance via Cross-Attention:} 
While the ControlNet branch dictates anatomical structure, the frozen diffusion backbone synthesizes the endoscopic appearance guided by a fixed text prompt: \textit{``highly detailed realistic bronchoscopy image, endoscopic view''}. The semantic information is integrated into the model through the cross-attention mechanism \cite{9}:
\begin{equation}
    \text{Attention}(Q, K, V) = \text{softmax}\left(\frac{QK^T}{\sqrt{d_k}}\right)V
\end{equation}
where latent image features form the Query ($Q$), and the text embeddings are projected into Key ($K$) and Value ($V$). Through this mechanism, the model learns the relationship between image regions and text tokens, enabling specific areas to generate corresponding visual patterns like mucosal surfaces or capillary structures. Unlike vanilla GAN architectures, which lack explicit anatomical and semantic control and rely entirely on the limited statistics of the training data, our text-prompted framework exploits the vast generative priors of the pre-trained diffusion model to produce highly varied textures under limited medical data conditions.

\textbf{4. Image Decoding and Output:} 
After the denoising process, the generated latent feature map is decoded into a full-resolution image. The final output is a synthesized bronchoscopy image that strictly follows the airway geometry of the original virtual simulator while exhibiting realistic tissue textures and lighting details.

\section{Results and Discussion}

In this section, we present a comprehensive evaluation of our proposed framework, comprising both quantitative metrics and qualitative visual comparisons against the conditional GAN baseline (BronchoGAN \cite{1}).

\subsection{Quantitative Evaluation}
To evaluate the quality of the synthesized bronchoscopy images, we employ four widely adopted image quality assessment metrics: Peak Signal-to-Noise Ratio (PSNR) \cite{14}, Structural Similarity Index (SSIM) \cite{15}, Fréchet Inception Distance (FID) \cite{16}, and Learned Perceptual Image Patch Similarity (LPIPS) \cite{17}. While PSNR and SSIM evaluate pixel-level and structural distortions relative to the synthetic baseline, FID and LPIPS measure the perceptual distance between the distribution of generated images and real data.

The quantitative results on the Edinburgh dataset are summarized in Table \ref{tab:quantitative}.

\begin{table}[htbp]
    \centering
    \caption{Quantitative comparison between BronchoGAN and our proposed method on the Edinburgh dataset. $\uparrow$ indicates higher is better, and $\downarrow$ indicates lower is better.}
    \label{tab:quantitative}
    \small\setlength{\tabcolsep}{3.5pt}
    \begin{tabular}{lcccc}
        \toprule
        Method & PSNR (dB) $\uparrow$ & SSIM $\uparrow$ & FID $\downarrow$ & LPIPS $\downarrow$ \\ \midrule
        BronchoGAN \cite{1} & \textbf{15.77} & \textbf{0.8841} & 185.08 & 0.4027 \\
        Ours & 15.43 & 0.8349 & \textbf{131.46} & \textbf{0.3500} \\ \bottomrule
    \end{tabular}
\end{table}

As shown in Table \ref{tab:quantitative}, our proposed diffusion-based framework achieves a substantial improvement in perceptual metrics. Specifically, the FID score drops significantly from 185.08 to 131.46, and the LPIPS distance decreases from 0.4027 to 0.3500. This clear margin demonstrates that our method generates images whose feature distributions are much closer to real clinical bronchoscopy data, capturing the true statistics of human tissue under endoscopic illumination.

Conversely, we observe a slight degradation in the pixel-level metrics, namely PSNR and SSIM. This phenomenon is perfectly aligned with the well-established \textit{perception-distortion tradeoff} in generative image synthesis \cite{18}. Because traditional virtual simulator images are inherently smooth and lack high-frequency details, any naive pixel-to-pixel translation or MSE-optimized network (like GANs with strong L1 regularization) can easily retain high PSNR/SSIM by producing blurred or untextured outputs. In contrast, our diffusion model introduces realistic, stochastic high-frequency details—such as complex mucosal surface irregularities and sharp specular reflections. Although these generated details do not align perfectly pixel-by-pixel with the simplified virtual references, they drastically elevate the subjective and objective perceptual realism of the clinical simulation.

\subsection{Qualitative Analysis}

\begin{figure}[htbp]
    \centering
    \includegraphics[width=\linewidth]{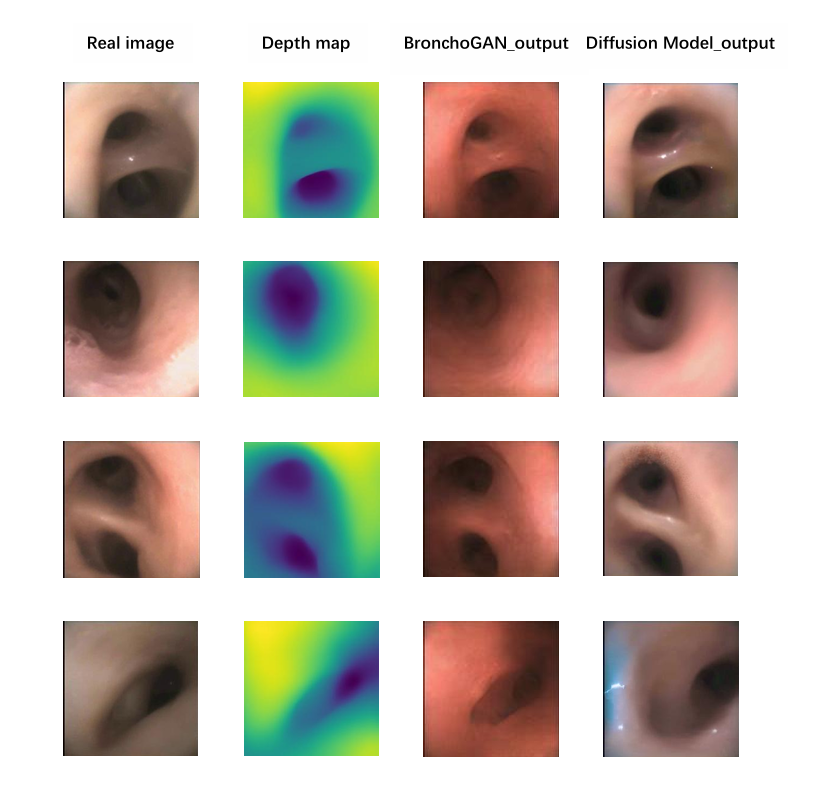}
    \caption {Qualitative comparison of real images, depth maps,
BronchoGAN outputs, and diffusion model outputs.}
    \label{fig:qualitative}
\end{figure}

To evaluate the visual quality of the synthesized bronchoscopy images, a qualitative comparison was conducted between the baseline BronchoGAN \cite{1} and the proposed ControlNet-based diffusion model. Figure \ref{fig:qualitative} presents representative testing examples.

As observed in Fig. \ref{fig:qualitative}, both methods preserve the anatomical structures. The major bronchial pathways, airway orientations, and bronchial opening structures generally follow the spatial layout provided by the depth maps, indicating that depth representations effectively guide structural geometry. 

However, noticeable differences exist in image appearance and texture quality. The BronchoGAN outputs tend to exhibit over-smoothed surfaces and uniform textures, resulting in a distinctly synthetic appearance. In contrast, the proposed diffusion framework generates more realistic tissue characteristics, smoother illumination transitions, and more natural surface reflections. For instance, our model successfully synthesizes specular reflections on the upper airway walls and clear highlight regions near the edges of bronchial openings, closely mimicking the lighting effects observed in real images. 

Overall, while slight blurring can still be observed in some regions, the diffusion-based framework produces more coherent color transitions and anatomically plausible mucosal textures than the baseline GAN model. These enhancements significantly reduce the visual discrepancy between synthesized outputs and real clinical bronchoscopy frames.

\section{Conclusion}

In this study, we presented a novel deep learning-based framework to bridge the visual domain gap between virtual simulator renderings and real bronchoscopy images. By decoupling structural guidance from texture synthesis, our approach utilizes depth maps to preserve anatomical geometry while employing a ControlNet-based diffusion model to generate realistic endoscopic appearances. 

Evaluations on ex-vivo sequences of the Edinburgh dataset \cite{12} demonstrated the superiority of our method over the BronchoGAN baseline \cite{1}. Qualitatively, the proposed framework successfully synthesizes complex clinical characteristics, including natural illumination, mucosal variations, and precise specular reflections. Quantitatively, it achieves significant improvements in FID \cite{16} and LPIPS \cite{17} metrics, indicating that the synthesized distributions closely align with real clinical data.

Despite these results, a primary limitation remains the inference efficiency. The iterative denoising steps required by diffusion models result in slower inference speeds compared to GAN-based approaches \cite{8, 9}. This currently limits the application of our framework in real-time medical simulation systems, which typically demand high frame rates for interactive training.

Future work will focus on investigating lightweight diffusion architectures or accelerated samplers to improve efficiency. Additionally, conducting user studies with clinical experts will be essential to further validate the practical utility of the synthesized images in medical education and training environments.

\end{document}